\documentclass[11pt,letterpaper]{article}
\ifdefined\pdfminorversion
\fi

\usepackage[margin=1in]{geometry}
\usepackage{microtype}
\usepackage[T1]{fontenc}
\usepackage[utf8]{inputenc}
\usepackage{lmodern}
\usepackage{amsmath}
\usepackage{amssymb}
\usepackage{bm}

\usepackage{graphicx}
\usepackage{booktabs}
\usepackage{array}
\usepackage{multirow}

\usepackage{cite}

\usepackage{hyperref}
\hypersetup{
  hidelinks,
  pdftitle={
    Beyond Success Rate: Phase-Conditioned Diagnosis
    of Behavior Cloning Policies for Robotic Manipulation
  },
  pdfauthor={Maria Saibaa and Claudio Zito},
  pdfsubject={Robotic manipulation and policy evaluation},
  pdfkeywords={
    behavior cloning, imitation learning,
    robotic manipulation, policy evaluation, PhaseDiag
  }
}
\title{
  Beyond Success Rate: Phase-Conditioned Diagnosis
  of Behavior Cloning Policies for Robotic Manipulation
}

\author{
  Maria Saibaa\\
  Albukhary International University\\
  \texttt{mariaadnan764@gmail.com}
  \and
  Claudio Zito\\
  Heriot-Watt University\\
  \texttt{C.Zito@hw.ac.uk}
}

\date{}

\begin{document}

\maketitle

\begin{center}
  \small Preprint
\end{center}

\begin{abstract}
When a robot trained by behavior cloning fails to complete a task, its overall success rate does not explain where or how it fails. A low score may reflect difficulty at a particular task stage, or different failure patterns across trials. We introduce PhaseDiag, a diagnostic framework that complements overall performance measures with stage-by-stage evaluation. By assessing policy behavior at meaningful points in a task, PhaseDiag provides a more detailed picture of a policy’s strengths and limitations than a single success rate can.

We apply PhaseDiag to behavior-cloning policies trained for 50 (BC-50) and 500 (BC-500) epochs in the robosuite simulation tasks Lift and Stack. The results reveal differences across task stages, training durations, and evaluation conditions that overall success rates alone would not show. They also indicate that longer training does not consistently improve all measures. These findings demonstrate the value of describing policy performance as a profile of capabilities and limitations, rather than reducing it to a single number. PhaseDiag is intended to complement standard evaluation metrics and support more informative analysis of policy failures.
\end{abstract}


\section{Introduction}
\label{sec:introduction}

Behavior cloning (BC) learns to map observations to actions from expert demonstrations, with applications in robotic manipulation, driving \cite{codevilla2018end}, and games \cite{pearce2023imitating}. However, deviations from demonstrated behavior can lead to unfamiliar states and accumulating errors \cite{ross2011dagger}. Training-time approaches address this through interactive data collection \cite{ross2011dagger}, noise injection \cite{laskey2017dart}, risk-aware intervention \cite{hoque2022thriftydagger}, and demonstration generation \cite{mandlekar2023mimicgen}. A complementary post-training question is whether a policy can complete a task when started at different meaningful stages, termed task phases.

Offline action agreement does not directly capture closed-loop behavior \cite{mandlekar2022what}, while aggregate success obscures differences between phases. Neither alone distinguishes difficulty reaching a phase from difficulty finishing when initialized there. Unlike runtime recovery methods \cite{reichlin2022manifold,zheng2026rewind}, \textbf{PhaseDiag} diagnoses trained policies without modifying them or intervening during continuation rollouts.

PhaseDiag combines offline imitation measurements with continuation tests from selected expert states to reveal phase-specific task-completion ability. Its central contribution is the diagnostic protocol, which evaluates completion from each state without assuming independent reachability. Initialization reconstructs controller and gripper history through expert-action replay before restoring the recorded physical state and refreshing the controller state. Expert continuations check the tested initializations, and already successful states are excluded.

BC policies trained for 50 and 500 epochs (BC-50 and BC-500) serve as diagnostic test cases on robosuite Lift and Stack \cite{zhu2020robosuite}, using demonstrations processed with robomimic \cite{mandlekar2022what}. Original checkpoints trained on all demonstrations and split-trained checkpoints evaluated on held-out demonstrations are reported separately. Comparisons characterize task- and phase-dependent outcomes rather than establish a superior training duration.

The main contributions are:
\begin{enumerate}
    \item A phase-conditioned protocol that measures task-completion ability from expert states independently of whether a policy can reach those states unaided.

    \item An initialization procedure using expert-prefix replay, physical-state restoration, controller refresh, and expert-continuation checks.

    \item An evaluation on Lift and Stack examining training-seed variability, continuation-budget sensitivity, and held-out action error alongside continuation success.
\end{enumerate}
\section{Related Work}
\label{sec:related-work}

\subsection{Behavior Cloning and Covariate Shift}

Behavior Cloning (BC) trains a policy via supervised regression on expert state-action pairs. While effective given sufficient demonstration coverage, BC policies are known to suffer from covariate shift: small execution errors move the policy into states absent from training, compounding over the episode length \cite{ross2011dagger}. A substantial line of work addresses this during training. DAgger \cite{ross2011dagger} iteratively queries the expert on states visited by the learned policy. ThriftyDAgger \cite{hoque2022thriftydagger} extends this by gating expert queries with state novelty and risk estimates. DART \cite{laskey2017dart} injects noise into expert demonstrations at collection time so the policy learns to correct deviations without additional queries. MimicGen \cite{mandlekar2023mimicgen} generates large demonstration sets from a small seed set to improve state coverage. These methods share a common goal: reducing covariate shift before or during training. PhaseDiag instead evaluates a policy after training is complete, without modifying the training procedure, demonstrations, or the policy itself.

\subsection{Beyond Aggregate Success Rate}

Recent work has increasingly recognized that a single binary success rate provides limited insight into policy behavior. StepEval \cite{elmallah2025stepeval} proposes an evaluation framework where vision-language models classify subgoal completion within a continuous rollout, producing a per-subgoal success vector rather than one aggregate outcome. This motivates granular evaluation: a policy may complete early subgoals reliably while consistently failing at a specific later step, a distinction a single success rate cannot express. Robomimic-based studies \cite{mandlekar2022what} similarly note a mismatch between offline training objectives and closed-loop evaluation.

PhaseDiag shares this motivation but differs in mechanism. StepEval asks which subgoals were achieved during a rollout, while PhaseDiag asks whether a policy can complete the task when independently initialized at different phases. Because StepEval evaluates subgoal completion along naturally generated rollouts, its measurements remain conditioned on the policy reaching those subgoals. PhaseDiag instead intervenes on the initial state of each diagnostic rollout, enabling later-phase competence to be probed independently of the policy's ability to reach that phase from the task initialization.

\subsection{State Restoration and Recovery Methods}

Prior work has investigated mechanisms for recovering imitation-learned policies when execution departs from familiar states. Back to the Manifold \cite{reichlin2022manifold} learns an explicit recovery policy that drives an agent toward the training-data manifold after detecting an out-of-distribution state, using learned actions rather than any form of state restoration. Rewind-IL \cite{zheng2026rewind} instead combines online failure detection with checkpoint-based state respawning, returning the robot to a semantically verified intermediate state before resuming execution.

Both aim to improve deployment reliability through runtime recovery, acting on a policy while it is actively deployed. In contrast, PhaseDiag uses expert-state restoration only as a controlled post-training evaluation intervention. The evaluated policy remains frozen, and no recovery, correction, or state reset occurs during the continuation rollout; we initialize the policy from expert states at different task phases purely to measure its probability of completing the remaining task from each.

\subsection{Position of This Work}

To our knowledge, we are not aware of prior work that uses semantic expert-state restoration specifically as a post-training diagnostic intervention to estimate the phase-conditioned continuation competence of a frozen imitation policy. PhaseDiag shares the goal of granular policy analysis with subgoal-level evaluation methods \cite{elmallah2025stepeval} and the use of intermediate task structure with recovery-oriented methods \cite{reichlin2022manifold}, \cite{zheng2026rewind}, but uses expert-state restoration exclusively as a controlled post-training intervention, without modifying the evaluated policy or intervening during deployment.

\section{Methodology}
\label{sec:methodology}

\subsection{Overview}

\begin{figure*}[t]
    \centering
    \includegraphics[width=0.9\textwidth]{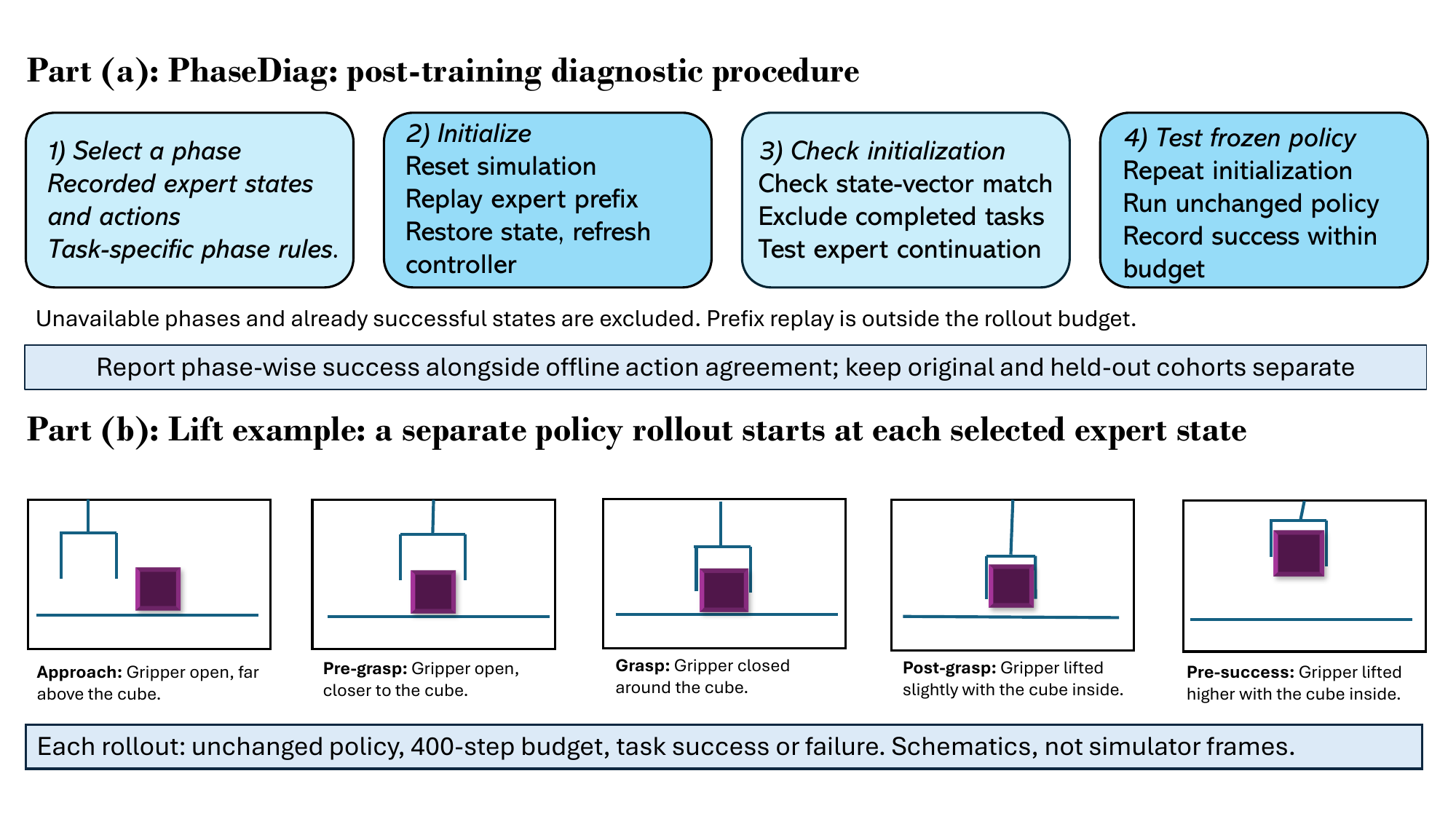}
    \caption{Overview of PhaseDiag.
    (a) Phase selection, initialization, validation,
    and frozen-policy evaluation.
    (b) Schematic Lift states illustrating the selected
    phases. Each state initializes a separate policy
    rollout with a 400-step continuation budget;
    the policy is not required to reach that state
    independently.}
    \label{fig:phasediag-overview}
\end{figure*}

PhaseDiag combines offline action-agreement metrics,
fresh-reset evaluation, and continuation from expert states
at semantic task phases. All evaluations use frozen policy
weights; expert-prefix replay serves only to initialize
continuation rollouts. Figure~\ref{fig:phasediag-overview} summarizes the diagnostic procedure and illustrates separate continuation rollouts from selected expert states in Lift.

\subsection{Simulation Environment and Tasks}

All experiments use robosuite~\cite{zhu2020robosuite} with a simulated Franka Panda arm and an operational space controller (OSC) configured for delta end-effector pose control (\texttt{OSC\_POSE}) under the BASIC composite controller configuration. We evaluate two manipulation tasks: Lift, requiring the robot to grasp a single cube and raise it above a fixed height threshold, and Stack, requiring the robot to grasp one cube and place it on a second. Stack additionally requires placement and tracking
two objects rather than one. Experiments run on Ubuntu 22.04, WSL2, Intel i5-1135G7 CPU, 3.7GB RAM, Python 3.11, robosuite 1.5.2, MuJoCo 3.3.0, with CPU-only training.

\subsection{Expert-State Recovery Analysis}

Demonstrations were collected via keyboard teleoperation using robosuite's built-in data-collection interface at a control frequency of 20 Hz. Each recorded episode stores the full MuJoCo simulator state at every timestep, not only the policy-facing observation, which is required for our state-restoration procedure (Section~\ref{sec:state-restoration}). Raw demonstrations were converted to structured low-dimensional observations using robomimic's dataset conversion pipeline \cite{mandlekar2022what}. Lift comprises 25 demonstrations with 18,503 state-action pairs, and Stack comprises 40 demonstrations with 26,601 state-action pairs.

\subsection{Policy Architecture and Training}

Policies use a 256--256--128 multilayer perceptron (MLP) with rectified linear unit (ReLU) activations and
training dropout $p=0.1$, mapping end-effector pose, gripper
joint positions, and object state (19 dimensions for Lift;
32 for Stack) to seven action dimensions: three position
deltas, three orientation deltas, and one gripper command.
Training uses Adam (learning rate $10^{-3}$, batch size 64)
with mean squared error (MSE) loss; BC-50 and BC-500 denote 50 and 500 epochs.

We report two cohorts separately. \emph{Original checkpoints}
use all 25 Lift or 40 Stack demonstrations, with seven and
three training seeds, respectively; their offline metrics
measure training-set fit. \emph{Split-trained checkpoints}
use 23/2 train/held-out demonstrations for Lift and 36/4 for
Stack, following the dataset masks, with seeds 42--44.
For each seed, checkpoints at epochs 50 and 500 come from
the same training run. Held-out demonstrations receive no
gradient updates and support offline and continuation
evaluation. Dropout is disabled during evaluation except for the Monte Carlo (MC) dropout diagnostic.
\subsection{Offline Imitation Quality}

Let $a_i,\hat{a}_i\in\mathbb{R}^{d}$ denote expert and
predicted actions for transition $i$, with $d=7$.
Predictions are evaluated with dropout disabled and
without action clipping. Mean absolute error (MAE), mean squared error (MSE),
and root mean squared error (RMSE) are computed over
all $N$ transitions and action dimensions:
\begin{equation}
\mathrm{MAE}
=
\frac{1}{Nd}\sum_{i=1}^{N}\sum_{j=1}^{d}
|a_{ij}-\hat{a}_{ij}|,
\label{eq:mae}
\end{equation}
\begin{equation}
\mathrm{MSE}
=
\frac{1}{Nd}\sum_{i=1}^{N}\sum_{j=1}^{d}
(a_{ij}-\hat{a}_{ij})^2,
\qquad
\mathrm{RMSE}=\sqrt{\mathrm{MSE}}.
\label{eq:rmse}
\end{equation}
Thus, longer demonstrations contribute more transitions.
Dimensions receive equal weight in the recorded action
representation; errors are not expressed in physical
position or rotation units.

Cosine similarity is averaged over the set $\mathcal{V}$
of transitions for which both action norms exceed $10^{-8}$:
\begin{equation}
\mathrm{Cos}
=
\frac{1}{|\mathcal{V}|}\sum_{i\in\mathcal{V}}
\frac{a_i^\top\hat{a}_i}
{\lVert a_i\rVert_2\lVert\hat{a}_i\rVert_2}.
\label{eq:cosine}
\end{equation}
Gripper agreement compares command signs:
\begin{equation}
\mathrm{GripperAcc}
=
\frac{1}{N}\sum_{i=1}^{N}
\mathbb{I}\!\left[
\operatorname{sign}(a_{i,d})
=
\operatorname{sign}(\hat{a}_{i,d})
\right].
\label{eq:gripper-accuracy}
\end{equation}
Zero is treated as a distinct sign. This measures command
agreement, not physical grasp success, and is reported
as a percentage.

For original checkpoints, these metrics describe fit to
training demonstrations. For split-trained checkpoints,
we report held-out MSE, computed separately per seed and
summarized by its mean and sample standard deviation
across seeds.

\subsection{Fresh-Reset Closed-Loop Evaluation}

The fresh-reset evaluation scripts run policies from
the environment's reset distribution, clipping actions
to $[-1,1]$ and checking task success over budgets of
400 steps for Lift and 500 for Stack. Historical
results report 20 episodes per task--policy label.
However, the available records do not identify the
exact checkpoints or reset seeds. These counts are
reported separately as historical context and are
not used for matched comparisons with the validated
continuation experiments.

\subsection{Phase-Conditioned Continuation Analysis}

Phase indices are selected from recorded states using
task-specific rules and held fixed across policies and
training seeds. Let $T$ denote the number of recorded
states, with indices starting at zero.

For Lift, let $r$ be the first index at which
gripper-to-cube distance is at most 0.05~m, $g$ the
start of the first three consecutive states satisfying
robosuite's grasp check, and $s$ the first index at
which cube height exceeds table height by 0.04~m.
Approach is $\lfloor r/2\rfloor$, falling back to
$\lfloor g/2\rfloor$ if $r$ is unavailable, then
$\lfloor T/4\rfloor$ if both are unavailable.
Pre-grasp is $g-1$ when $g>0$, otherwise $r$ if
available. Grasp is $g$; Post-grasp is
$g+\lfloor(s-g)/2\rfloor$ when $s>g+1$; and
Pre-success is $s-1$ when $s>0$. Phases lacking
the required indices are unavailable.

For Stack, Approach is $\lfloor0.05T\rfloor$.
Grasp-transport is the first index where cube A
satisfies the grasp check and its height exceeds
table height by 0.04~m. Near-placement is the first
index at or after Grasp-transport where horizontal
cube separation is below 0.05~m, cube A remains
grasped, and task success is false. These are
phase-selection heuristics, not identical task-success
conditions.

Each available phase initializes a separate rollout.
Primary continuation budgets are 400 steps for Lift
and 500 for Stack, with sensitivity checks at 1600
and 1000 steps, respectively. Expert-prefix replay
does not count toward these budgets. Unavailable
phases and initially successful states are excluded.
Original-cohort evaluation uses all 25 Lift
demonstrations and the first 15 numerically ordered
Stack demonstrations; split-trained evaluation uses
the two Lift and four Stack held-out demonstrations.

\subsection{State Restoration Protocol}
\label{sec:state-restoration}

Physical-state restoration alone does not reconstruct
controller and gripper history. We therefore reproduce
the collection-time initialization using the demonstration's
saved XML and initial simulator state, then replay its
recorded action prefix up to the selected phase. To remove
accumulated replay drift, we overwrite the simulator state
with the recorded phase state, force a controller update,
and refresh observations while retaining the reconstructed
controller and gripper history.

We validate initialization by checking exact agreement with
the recorded simulator-state vector, excluding already
successful states, and testing recorded expert continuation.
Expert continuation succeeds from all 45 evaluated Stack
states and all 121 available Lift states; four Lift phase
entries are unavailable. All 12 held-out Stack states also
pass, while the ten held-out Lift states are included in
the Lift validation. These checks support the tested
initializations without establishing identical hidden
simulator state. After initialization, the frozen policy
acts without further expert intervention; success measures
continuation from an expert state, not the ability to reach it.

\subsection{Reproducibility Protocol}

For the original cohort, training used seven independent
seeds for Lift (42--48) and three for Stack (42--44).
For each seed, BC-50 and BC-500 are checkpoints saved
at epochs 50 and 500 of the same training run.
Phase-conditioned continuation was evaluated for each
checkpoint using the same selected expert states and
budgets. Initially successful states were excluded,
including an explicit check of the restored
Near-placement states.

\subsection{Exploratory MC-Dropout Diagnostic}

For the original Lift checkpoints, we enable dropout
and generate 30 unclipped action predictions per
phase observation. We fit a diagonal Gaussian using
the per-dimension variances $v_j$, computed with
divisor 30, and calculate
\begin{equation}
H_{\mathrm{proxy}}
=
\frac{1}{2}\sum_{j=1}^{7}
\log\!\left(2\pi e\,(v_j+10^{-8})\right).
\end{equation}
Values are averaged across available demonstration
states and seven training seeds for each training
duration. This differential-entropy proxy is measured
in nats and can be negative. It depends on action
scaling, ignores cross-dimensional dependence, and
does not represent the entropy of clipped executed
actions or calibrated policy uncertainty.

\section{Results}
\label{sec:results}

\subsection{Offline Imitation Quality}

Table~\ref{tab:offline-imitation-quality} reports action-prediction
agreement on the demonstrations used to train the original
checkpoints. For these checkpoints, BC-500 has lower RMSE and MAE and higher cosine similarity and gripper sign agreement than BC-50 on both tasks. These measurements describe training-set fit; they do not establish performance on held-out demonstrations or closed-loop task success.

\begin{table}[t]
\centering
\caption{Training-Set Imitation Metrics for the Original Checkpoints}
\label{tab:offline-imitation-quality}
\begin{tabular}{llcccc}
\hline
\textbf{Task} & \textbf{Policy} & \textbf{RMSE $\downarrow$}
& \textbf{MAE $\downarrow$} & \textbf{Cosine $\uparrow$}
& \textbf{Gripper Acc. $\uparrow$} \\
\hline
Lift  & BC-50  & 0.1337 & 0.0250 & 0.9422 & 98.0\% \\
Lift  & BC-500 & 0.1139 & 0.0194 & 0.9560 & 98.4\% \\
Stack & BC-50  & 0.1615 & 0.0407 & 0.9061 & 96.3\% \\
Stack & BC-500 & 0.1460 & 0.0334 & 0.9234 & 97.0\% \\
\hline
\end{tabular}
\end{table}

For the separate split-trained cohort,
Table~\ref{tab:heldout-offline} reports held-out action MSE,
averaged over transitions and all seven action dimensions
within each seed. BC-500 has slightly lower mean MSE on
Lift but higher MSE on Stack. Thus, the training-set
improvements in Table~\ref{tab:offline-imitation-quality}
should not be interpreted as evidence of uniformly
improved held-out prediction.

\begin{table}[t]
\centering
\caption{Held-out action MSE for split-trained checkpoints:
mean $\pm$ sample standard deviation (SD)
across three seeds (42--44). Evaluation uses two Lift and four Stack demonstrations.}
\label{tab:heldout-offline}
\small
\begin{tabular}{|l|c|c|}
\hline
\textbf{Task} & \textbf{BC-50} & \textbf{BC-500} \\
\hline
Lift  & $0.01755 \pm 0.00178$ & $0.01672 \pm 0.00180$ \\
Stack & $0.02857 \pm 0.00178$ & $0.03416 \pm 0.00330$ \\
\hline
\end{tabular}
\end{table}

\subsection{Historical Fresh-Reset Evaluation}

Table~\ref{tab:fresh-reset-success} reproduces the
historical fresh-reset counts under their original
task and training-duration labels. The available
records do not establish exact checkpoint identities
or reset seeds. We therefore retain these counts
only as historical context, not as a reproducible
baseline or a matched comparison with the corrected
continuation evaluations. They do not establish
fresh-reset performance for the split-trained cohort.

\begin{table}[t]
\centering
\caption{Historical fresh-reset counts.
Checkpoint identities and reset seeds are unresolved;
labels reproduce the original report.}
\label{tab:fresh-reset-success}
\begin{tabular}{llc}
\hline
\textbf{Task} & \textbf{Reported policy} & \textbf{Success} \\
\hline
Lift  & BC-50  & 0/20 \\
Lift  & BC-500 & 0/20 \\
Stack & BC-50  & 0/20 \\
Stack & BC-500 & 0/20 \\
\hline
\end{tabular}
\end{table}

\subsection{Phase-Conditioned Continuation Analysis (Lift)}

Table~\ref{tab:lift-phase-conditioned-success} reports
corrected continuation success for the original checkpoints
across seven training seeds (42--48), with a 400-step budget.
Both policies achieve 0\% at Approach but substantially
higher success from later expert states. BC-500 has slightly
higher means at each subsequent phase, with differences
small relative to seed variability. Extending the budget
to 1600 steps leaves BC-50 unchanged and increases BC-500's
Pre-grasp, Grasp, and Post-grasp means by approximately
0.6 percentage points each. These results describe
continuation from training-demonstration states.

\begin{table}[t]
\centering
\caption{Lift continuation success (\%) for original
checkpoints at 400 steps: mean $\pm$ sample SD across
seven seeds. $n$ denotes valid states per seed.}
\label{tab:lift-phase-conditioned-success}
\small
\begin{tabular}{|l|c|c|c|}
\hline
\textbf{Phase} & $n$ & \textbf{BC-50} & \textbf{BC-500} \\
\hline
Approach    & 25 & $0.0 \pm 0.0$   & $0.0 \pm 0.0$ \\
Pre-grasp   & 25 & $72.6 \pm 11.4$ & $73.1 \pm 7.9$ \\
Grasp       & 23 & $78.9 \pm 12.2$ & $79.5 \pm 8.6$ \\
Post-grasp  & 23 & $73.9 \pm 11.5$ & $75.8 \pm 4.9$ \\
Pre-success & 25 & $98.9 \pm 3.0$  & $99.4 \pm 1.5$ \\
\hline
\end{tabular}
\end{table}

\subsection{Phase-Conditioned Continuation Analysis (Stack)}

Table~\ref{tab:stack-phase-conditioned-continuation} reports
corrected continuation success for the original checkpoints
across three training seeds (42--44), using 15 demonstration states per phase and a 500-step budget. Both policies achieve 0\% at Approach. BC-500 has higher mean success at Grasp-transport (11.1\% versus 4.4\%) and Near-placement
(15.6\% versus 6.7\%), although success remains low and
varies across seeds. At 1000 steps, Near-placement success
increases to 22.2\% for BC-500 and 13.3\% for BC-50.
These results describe continuation from training-demonstration
states; held-out evaluation is reported separately.

\begin{table}[t]
\centering
\caption{Stack continuation success (\%) for original
checkpoints at 500 steps: mean $\pm$ sample SD across
three seeds (42--44), using the same 15 demonstration
states per phase for each seed.}
\label{tab:stack-phase-conditioned-continuation}
\small
\begin{tabular}{|l|c|c|}
\hline
\textbf{Phase} & \textbf{BC-50} & \textbf{BC-500} \\
\hline
Approach        & $0.0 \pm 0.0$ & $0.0 \pm 0.0$ \\
Grasp-transport & $4.4 \pm 7.7$ & $11.1 \pm 3.8$ \\
Near-placement  & $6.7 \pm 6.7$ & $15.6 \pm 7.7$ \\
\hline
\end{tabular}
\end{table}
\subsection{Held-Out Phase Continuation}

Table~\ref{tab:heldout-continuation} evaluates the separate
split-trained cohort on demonstrations excluded from
training. Both policies fail from Approach on both tasks.
On Lift, BC-50 succeeds from all later evaluated states;
BC-500 reaches the same rates when the budget increases
from 400 to 1600 steps. On Stack, mean Near-placement success is tied, while mean Grasp-transport success is higher for BC-500 in this evaluation. At 1000 steps, Grasp-transport success rises to 33.3\% for BC-50 and 41.7\% for BC-500; other Stack rates are unchanged. These descriptive comparisons involve only two held-out Lift demonstrations and four for Stack, limiting generalization claims.

\begin{table}[t]
\centering
\caption{Held-out continuation success (\%, mean $\pm$
sample SD across seeds 42--44). Budgets are 400 steps
for Lift and 500 for Stack. Each seed uses the same
two Lift or four Stack states per phase.}
\label{tab:heldout-continuation}
\small
\setlength{\tabcolsep}{4pt}
\begin{tabular}{|l|l|c|c|}
\hline
\textbf{Task} & \textbf{Phase} &
\textbf{BC-50} & \textbf{BC-500} \\
\hline
Lift & Approach    & $0.0 \pm 0.0$   & $0.0 \pm 0.0$ \\
     & Pre-grasp   & $100.0 \pm 0.0$ & $83.3 \pm 28.9$ \\
     & Grasp       & $100.0 \pm 0.0$ & $83.3 \pm 28.9$ \\
     & Post-grasp  & $100.0 \pm 0.0$ & $83.3 \pm 28.9$ \\
     & Pre-success & $100.0 \pm 0.0$ & $100.0 \pm 0.0$ \\
\hline
Stack & Approach        & $0.0 \pm 0.0$   & $0.0 \pm 0.0$ \\
      & Grasp-transport & $16.7 \pm 14.4$ & $33.3 \pm 28.9$ \\
      & Near-placement  & $41.7 \pm 14.4$ & $41.7 \pm 14.4$ \\
\hline
\end{tabular}
\end{table}

\subsection{Validation of Near-Placement Starting States}

None of the evaluated Stack Near-placement states initially
satisfies the task success criterion. Recorded expert
continuations succeed within 49--139 steps for the original
15 demonstrations and 72--113 steps for the four held-out
demonstrations. These checks exclude already-completed
initializations but do not establish equal difficulty
across phases or demonstrations.

\section{Discussion}
\label{sec:discussion}

\subsection{Interpretation of Key Findings}

Continuation success depends strongly on the selected
starting phase. At the primary budgets, both checkpoint
cohorts achieve zero success from Approach on both tasks,
whereas later expert states permit successful continuation.
This measures competence conditional on an expert-provided
starting state; it does not establish that a policy can
reach that state unaided or identify the cause of failure.

The BC-50 and BC-500 comparisons show task- and
phase-dependent outcomes. For the original checkpoints,
BC-500 records higher mean continuation success at every
phase after Approach on both tasks
(Tables~\ref{tab:lift-phase-conditioned-success}
and~\ref{tab:stack-phase-conditioned-continuation}).
For the split-trained cohort, BC-50 records higher mean
success at Lift Pre-grasp, Grasp, and Post-grasp at 400
steps, while Pre-success is tied
(Table~\ref{tab:heldout-continuation}). On held-out Stack
states at 500 steps, mean Grasp-transport success is
higher for BC-500, while Near-placement is tied
(Table~\ref{tab:heldout-continuation}). BC-500 records
closer training-set action agreement
(Table~\ref{tab:offline-imitation-quality}), but its
held-out action MSE is slightly lower on Lift and higher
on Stack (Table~\ref{tab:heldout-offline}). These
comparisons do not establish statistical superiority, a
consistent advantage for either training duration, or a
general link between offline error and continuation
success.

Continuation budgets also affect interpretation. Extending
Lift's budget from 400 to 1600 steps eliminates the
held-out cohort's observed BC-50/BC-500 success-rate
differences. On Stack, a longer budget improves some
Grasp-transport outcomes. Phase comparisons therefore
reflect both the selected state and the time available
to complete the remaining task.

As shown in Table~\ref{tab:entropy-analysis}, the exploratory MC-dropout proxy is higher at
Pre-success than at the other reported phases,
but Approach is not its minimum. These phase-level
averages do not establish whether uncertainty
predicts individual rollout outcomes.

\begin{table}[t]
\centering
\caption{Mean MC-dropout entropy proxy (nats) for
validated Lift states across seven training seeds:
25 states per seed, except Grasp and Post-grasp (23).}
\label{tab:entropy-analysis}
\begin{tabular}{lcc}
\toprule
Phase & BC-50 & BC-500 \\
\midrule
Approach    & $-36.11$ & $-36.15$ \\
Pre-grasp   & $-35.78$ & $-36.50$ \\
Grasp       & $-36.14$ & $-36.68$ \\
Post-grasp  & $-36.37$ & $-36.68$ \\
Pre-success & $-34.57$ & $-33.68$ \\
\bottomrule
\end{tabular}
\end{table}

\subsection{Implications for Evaluation Practice}

Offline action agreement, fresh-reset success, and
expert-state continuation answer different questions.
Continuation evaluates completion from a specified
starting state without requiring the policy to reach
that state unaided. Its interpretation therefore
requires explicit phase-selection rules, initialization
checks, and rollout budgets.

Comparisons should use the same starting states and
budgets and distinguish training-demonstration states
from held-out states. Differences across tasks or
cohorts cannot be attributed solely to task structure
or training duration because the demonstrations,
starting-state distributions, and remaining task
difficulty also differ.

\subsection{Limitations}

PhaseDiag could accommodate larger demonstration sets and additional tasks through suitable phase-selection and initialization procedures, but broader applicability and scalability remain unvalidated. The present evaluation covers feedforward BC policies on two simulated tasks using small, single-operator datasets. The original cohort uses seven Lift and three Stack seeds; the split-trained cohort uses three seeds per task but only two held-out Lift and four held-out Stack demonstrations, so the findings describe task- and phase-dependent outcomes within this setting rather than general BC behavior. Reported standard deviations reflect training-seed variability, not confidence intervals for generalization.

Phase selection relies on task-specific heuristics, and continuation success depends on starting states and rollout budgets. Expert-prefix reconstruction and expert continuation support the tested initializations but do not prove exact restoration of all hidden simulator state. Results measure completion from expert states, not autonomous reachability, arbitrary-failure recovery, or real-robot performance. The MC-dropout diagnostic remains exploratory, without established calibration or predictive validity. Finally, historical fresh-reset records lack sufficiently identified checkpoints and reset seeds to support matched comparisons with the continuation evaluations.

\subsection{Future Work}

Future work should evaluate larger held-out demonstration
sets, additional tasks, and multiple policy architectures.
Fresh-reset evaluations should record checkpoint identities
and reset seeds to enable comparisons with continuation
results. Sensitivity studies should vary phase-selection
thresholds and continuation budgets. Uncertainty estimates
should be tested against individual rollout outcomes,
rather than phase averages alone. Extensions to
vision-language-action policies and physical robots
will require suitable initialization procedures and
separate validation.

\section{Conclusion}
\label{sec:conclusion}
We presented PhaseDiag, a framework for evaluating frozen
behavior-cloning policies through continuation from expert
states at semantic task phases. The initialization protocol
reconstructs controller and gripper history through expert
prefix replay, restores the recorded physical state, and
is checked using expert continuation.

Across Lift and Stack, success depends on the selected
starting phase and continuation budget. At the primary
budgets, both the original and split-trained cohorts fail
from Approach but achieve successful continuations from
later states. Held-out results show no uniform advantage
from longer training across offline error and continuation
success, although the small demonstration sets limit
generalization claims.

Phase-conditioned continuation complements action-agreement
metrics by measuring task completion from specified expert
states. It does not establish autonomous reachability of
those states or explain the cause of policy failure.
Larger held-out evaluations are needed to assess the
generality of the observed patterns.

\section*{Code Availability}

The PhaseDiag code repository is available at:
\url{https://github.com/Maria20232/phasediag}.

\end{document}